%% file: main.tex
\documentclass[10pt,twocolumn,letterpaper]{article}

\PassOptionsToPackage{table}{xcolor}

\usepackage[pagenumbers]{cvpr} 

\usepackage[T1]{fontenc}

\usepackage{array,makecell,threeparttable}
\input{preamble}

\providecommand{\na}{\textendash}

\definecolor{cvprblue}{rgb}{0.21,0.49,0.74}
\usepackage[pagebackref,breaklinks,colorlinks,allcolors=cvprblue]{hyperref}

\def\confName{CVPR}
\def\confYear{2027}

\title{UniScene: A Unified Generative Scene Model for Jointly Predicting Appearance, Geometry, and Semantics from Sparse Views}

\author{%
Tingjun Li\textsuperscript{1}\quad
He Guan\textsuperscript{2}\quad
Yuxi Wang\textsuperscript{1,*}\quad
Guoqiang Zhong\textsuperscript{1,*}\quad
Zhaoxiang Zhang\textsuperscript{3,4}\\[0.5em]
\parbox{\dimexpr\textwidth-2\tabcolsep\relax}{\centering
\textsuperscript{1}Ocean University of China\qquad\textsuperscript{2}five-ages\qquad
\textsuperscript{3}University of Chinese Academy of Sciences\\
\textsuperscript{4}Institute of Automation, Chinese Academy of Sciences}\\[0.3em]
{\tt\small 15220071995@163.com, yuxiwang93@gmail.com, gqzhong@ouc.edu.cn}
}

\begin{document}
\maketitle
\input{fig/teaser}
\input{sec/0_abstract}    
\input{sec/1_intro}
\input{sec/2_releated}

\input{sec/3_method}

\input{sec/4_exp}

\input{sec/5_conclusion}
\input{sec/6_acknowledgments}{}
{
    \small
    \bibliographystyle{ieeenat_fullname}
    \bibliography{main}
}


\end{document}

%% file: preamble.tex
\usepackage{cuted} 

\usepackage{currfile} 

\usepackage{caption} 

\newcommand{\best}[1]{\cellcolor{red!40}\textbf{#1}}
\newcommand{\second}[1]{\cellcolor{orange!40}\textbf{#1}}
\newcommand{\third}[1]{\cellcolor{yellow!40}\textbf{#1}}

\newcommand{\red}[1]{{\color{red}#1}}

\newcommand{\orange}[1]{{\color{orange}#1}}
\newcommand{\yellow}[1]{{\color{yellow}#1}}



%% file: fig/teaser.tex
\begin{strip}
\centering
\includegraphics[width=.99\linewidth]{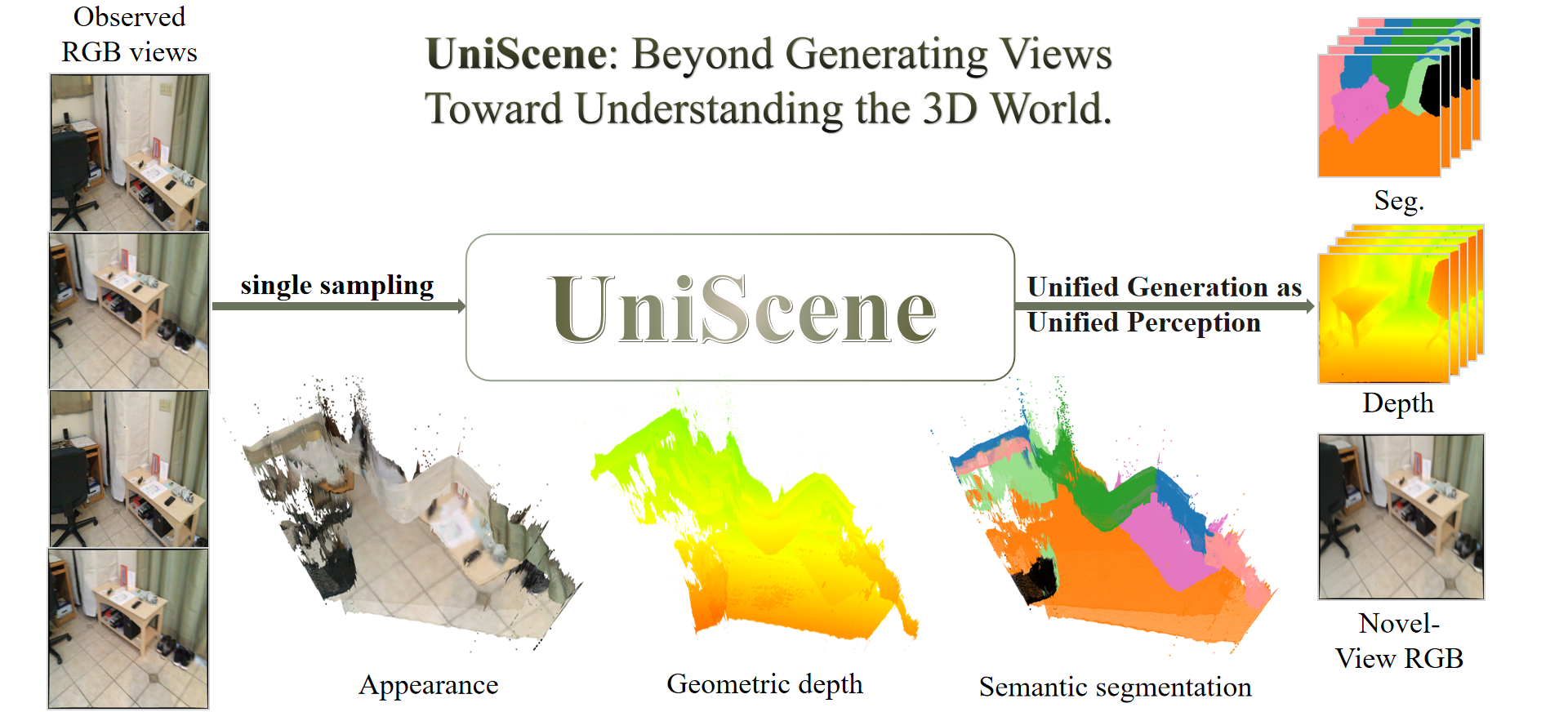}
\captionsetup{hypcap=false}
\captionof{figure}{Given sparse input views, UniScene jointly generates novel-view RGB images per-view depth and semantic maps in a single sampling pass. Per view outputs appear on the right, with the corresponding 3D reconstructions below.}
\captionsetup{hypcap=true}
\label{fig:\currfilebase}%
\end{strip}

%% file: sec/0_abstract.tex
\begin{abstract}
Jointly generating novel-view appearance, geometry, and semantic maps from sparse calibrated RGB observations remains underexplored. 
We present UniScene, a unified generative framework that models these properties as visual modalities in a shared latent canvas. 
We use the frozen encoder of a pretrained video generative model to independently map RGB images, color encoded relative depth maps, and palette encoded semantic maps into a common latent space. Their latents are spatially concatenated and jointly denoised by a LoRA adapted video diffusion Transformer. Dense DINOv3 features from observed views provide observation visual conditioning through a dedicated cross-attention pathway, while ground truth depth establishes cross view surface correspondences for multi-modal consistency during training. At inference, the pretrained generative model's decoder reconstructs all three modalities from the generated latents. RGB is recovered directly, while deterministic inverse color mappings recover relative depth values and semantic labels from the decoded geometry and semantic maps, without separate task specific prediction heads. On ScanNet, UniScene achieves 21.18\,dB target-view PSNR, 55.89\% target-view mIoU, and 0.061 target-view geometry AbsRel using per view ground truth median alignment, outperforming prior state-of-the-art methods on most metrics. Follow us at https://tingtingpius.github.io/Uniscene.
\end{abstract}

%% file: sec/1_intro.tex
\section{Introduction}
\label{sec:introduction}

Given sparse calibrated RGB observations, scene modeling requires recovering not only appearance at unseen viewpoints but also the underlying geometry and semantic content. These properties describe complementary aspects of the same scene, and their predictions should remain consistent across viewpoints. We therefore study the joint prediction of RGB appearance, per view depth maps, and semantic maps from sparse multi view observations. In our setting, geometry is represented by the generated depth maps and the point clouds obtained by back projecting them using camera parameters.

Existing approaches address scene geometry and semantics through different representation paradigms. Geometry oriented methods such as DUSt3R~\cite{Wang_2024_CVPR}, MASt3R~\cite{DBLP:conf/eccv/LeroyCR24}, and VGGT~\cite{wang2025vggt} recover 3D structure from images, while semantic methods learn visual or language aligned representations for image level or 3D scene understanding~\cite{li2022lseg,peng2022openscene,Qin_2024_CVPR}. Uni3R~\cite{sun2025uni3r} further combines appearance, geometry, and semantics in a Gaussian scene representation. Although these methods advance geometric and semantic scene modeling, explicit 3D representations and task specific semantic features differ from a generative formulation that jointly generates appearance, depth maps, and semantic maps within a shared latent space.

Recent works explore generative models as general purpose visual learners for scene modeling and dense perception. Gen3R~\cite{Huang_2026_CVPR} jointly generates appearance and geometry using VGGT derived features and a learned geometry adapter. GenCeption~\cite{DBLP:conf/eccv/WangZKUWZCHABZS26} adapts video generative pretraining to instruction conditioned dense perception, while Vision Banana~\cite{DBLP:journals/corr/abs-2604-20329} formulates visual prediction through color encoded image generation. GenSight~\cite{feng2026gensight} explores shared video representations for generation and dense perception. However, whether a pretrained generative model can use its own encoder and denoising backbone as a shared representation and predictor for jointly modeling appearance, geometry, and semantics across observed and target views from sparse calibrated RGB observations remains underexplored.

To address this gap, we present UniScene, a unified generative framework that uses the pretrained generative model's own encoder and denoising backbone to jointly model RGB appearance, relative depth maps, and semantic maps, without modality-specific latent adapters or separate geometry and semantic prediction heads. The framework comprises three complementary components: a unified multi-modal latent canvas for organizing the three modalities into a shared representation, observation grounded joint generation for integrating dense visual features from observed views and camera conditioning, and surface-aligned cross-view consistency for enforcing agreement at corresponding 3D surface locations.

Extensive experiments on ScanNet demonstrate that UniScene achieves state-of-the-art performance on 90\% of the evaluated metrics across novel-view appearance synthesis, observed and novel-view semantic prediction, and observed and novel-view geometry estimation.

Our main contributions are summarized as follows:
\begin{itemize}
    \item We formulate a unified multi-modal generative framework for jointly modeling RGB appearance, geometry, and semantics. The framework encodes RGB images, per view depth maps, and semantic maps into a shared canvas and jointly denoises them with a pretrained video diffusion model, enabling cross modal interaction without separate geometry or semantic prediction heads.

    \item We develop observation grounded visual conditioning that injects dense DINOv3 features from observed RGB views through a dedicated cross-attention pathway, providing visual guidance for multi-modal generation.

    \item We introduce surface aligned cross-view supervision that uses ground truth depth to establish correspondences, constraining appearance, geometry, and semantic predictions at corresponding 3D locations.
\end{itemize}

%% file: sec/2_releated.tex
\section{Related Work}
\label{sec:related-work}

\begin{figure*}[t]
    \centering
    \includegraphics[width=0.98\linewidth]{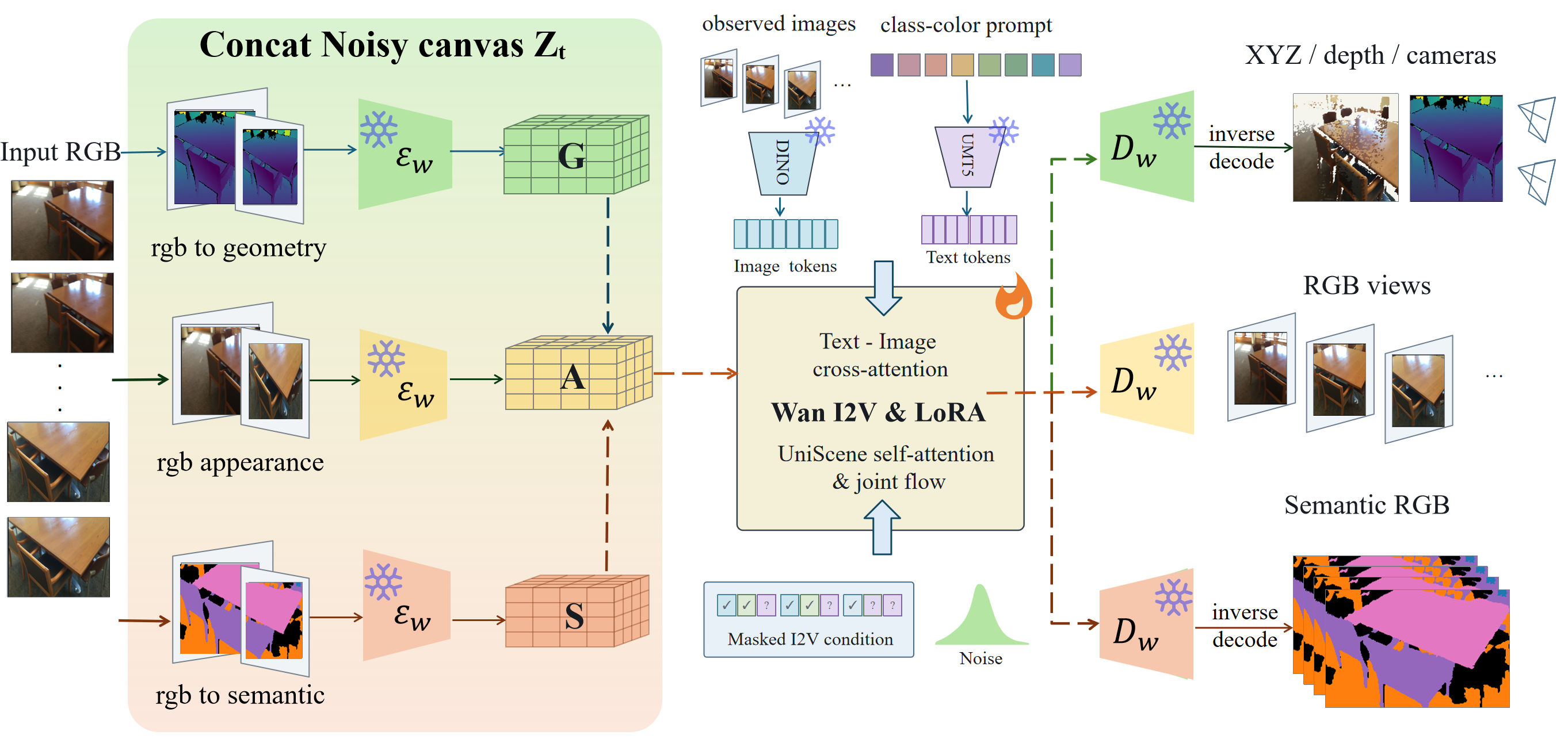}
    \caption{Overview of UniScene. A frozen VAE encodes RGB appearance, color encoded relative depth maps, and palette encoded semantics into modality specific latents. Their concatenation forms a unified canvas that a LoRA adapted pretrained video diffusion Transformer jointly denoises. Observed-view DINOv3 features provide visual conditioning, while ground truth depth based correspondences enforce cross-view surface consistency during training.}
    \label{fig:pipeline}
\end{figure*}

\noindent\textbf{Geometry Estimation and Novel View Synthesis}
Geometry estimation aims to recover scene structure from visual observations, ranging from per pixel depth to multi view 3D geometry. Monocular approaches, such as DPT~\cite{Ranftl_2021_ICCV}, Depth Anything~\cite{Yang_2024_CVPR}, and Depth Anything V2~\cite{yang2024neurips-depth}, estimate depth from learned visual representations. Multi view methods instead exploit geometric correspondences across images. DUSt3R~\cite{Wang_2024_CVPR} and MASt3R~\cite{DBLP:conf/eccv/LeroyCR24} use dense point prediction and matching, whereas Fast3R~\cite{Yang_2025_CVPR}, Spann3R~\cite{wang20253dreconstruction}, and CUT3R~\cite{Wang_2025_CVPR} employ memory based aggregation and recurrent updates. VGGT~\cite{wang2025vggt} further extends multi view reconstruction by jointly predicting camera parameters and geometric attributes from image collections.

Novel-view synthesis focuses on rendering scene appearance from viewpoints beyond the available observations. Neural Radiance Fields (NeRF)~\cite{mildenhall2020nerf} represent scenes as continuous radiance fields, while generalizable methods such as pixelNeRF~\cite{yu2020pixelnerf}, IBRNet~\cite{Wang_2021_CVPR}, and MVSNeRF~\cite{Chen_2021_ICCV} incorporate image features and multi view geometry for rendering at unseen viewpoints. 3D Gaussian Splatting~\cite{kerbl2023gaussian} introduces an explicit Gaussian representation, which pixelSplat~\cite{Charatan_2024_CVPR} and MVSplat~\cite{656fbbdf1467447585927f7464f80edf} extend to sparse view reconstruction and novel-view rendering. PUGS~\cite{li2026pugs} models physics-guided uncertainty
in underwater dynamic Gaussian reconstruction, while PanoGS~\cite{he2026panogs} uses panorama-based stylization to preserve style and geometry consistency across views. Although these methods advance geometric recovery and appearance synthesis, they do not explicitly formulate appearance, geometry, and semantics as jointly generated modalities within a shared latent representation.

\noindent\textbf{Semantic Scene Representations}
Semantic scene understanding aims to identify and represent object and scene categories from visual observations. Image level approaches primarily rely on dense prediction architectures, self supervised visual representations, and language aligned features. Fully supervised architectures, including FCN~\cite{long2014fcn}, U-Net~\cite{ronneberger2015unet}, DeepLabv3+~\cite{chen2018deeplabv3plus}, SegFormer~\cite{xie2021segformer}, and Mask2Former~\cite{Cheng_2022_CVPR}, establish effective frameworks for dense semantic prediction. Self supervised methods such as Vision Transformers (ViT)~\cite{dosovitskiy2020vit}, DINO~\cite{caron2021dino}, DINOv2~\cite{oquab2023dinov2} and DINOv3~\cite{simeoni2025dinov3} learn transferable visual representations that support dense recognition. Complementary language aligned approaches, including CLIP~\cite{Radford_2021_ICML}, LSeg~\cite{li2022lseg}, and DenseCLIP~\cite{Rao_2022_CVPR}, connect visual features with language supervision, while GroupViT~\cite{Xu_2022_CVPR} and OpenSeg~\cite{Ghiasi_2022_ECCV} extend semantic understanding to grouping and open vocabulary segmentation.

For 3D scene understanding, semantic information is incorporated into geometric representations to support spatially grounded recognition and scene level reasoning. OpenScene~\cite{peng2022openscene} aligns 3D points with visual and language features. GGSD~\cite{wang2024ggsd} further exploits geometrically coherent superpoints to enforce semantic consistency during 2D-to-3D feature distillation, followed by EMA-based self-distillation to improve 3D semantic representations, while LERF~\cite{kerr2023lerf}, LangSplat~\cite{Qin_2024_CVPR}, Feature 3DGS~\cite{zhou2023feature3dgs}, and FMGS~\cite{zuo2024fmgs} integrate semantic or foundation model features into radiance fields and Gaussian representations. SAGD~\cite{hu2026sagd} improves object segmentation boundaries in Gaussian scenes through Gaussian
decomposition and training-free lifting of 2D segmentation masks. Uni3R~\cite{sun2025uni3r} further predicts semantic Gaussian representations from unposed multi-view images, supporting appearance synthesis, depth prediction, and open vocabulary segmentation. Unlike attaching semantic features to explicit 3D representations, UniScene treats semantic maps as generation targets alongside appearance and relative depth, recovering semantic labels via a fixed palette.

\noindent\textbf{Generative Models for Scene Synthesis and Perception}
Generative models provide a common framework for synthesizing visual content through learned data distributions. Denoising Diffusion Probabilistic Models~\cite{ho2020ddpm} and Denoising Diffusion Implicit Models~\cite{song2020ddim} generate samples through iterative denoising, while Latent Diffusion Models~\cite{Rombach_2022_CVPR} and Diffusion Transformers~\cite{Peebles_2023_ICCV} extend this process to compressed representations and Transformer based architectures. Video Diffusion Models further model spatiotemporal visual content, while Flow Matching~\cite{lipman2023flow} and Rectified Flow~\cite{DBLP:conf/iclr/LiuG023} provide alternative continuous formulations for generative modeling. Pretrained video generation models such as Wan~\cite{wan2025software} provide a foundation for extending these generative capabilities to multi-view visual prediction.

Beyond image and video synthesis, generative priors have been explored for dense visual prediction, including depth estimation, video depth, surface normal prediction, and dynamic scene geometry. Marigold~\cite{Ke_2024_CVPR}, GenCeption~\cite{DBLP:conf/eccv/WangZKUWZCHABZS26}, DepthCrafter~\cite{Hu_2025_CVPR}, NormalCrafter~\cite{Bin_2025_ICCV}, and Geo4D~\cite{Jiang_2025_ICCV} investigate generative formulations for these dense prediction tasks. DICEPTION~\cite{NEURIPS2025_395371f7} and Vision Banana~\cite{DBLP:journals/corr/abs-2604-20329} formulate dense perception as color encoded visual generation. GenCeption~\cite{DBLP:conf/eccv/WangZKUWZCHABZS26} adapts video generative pretraining to instruction conditioned feed forward perception, while GenSight~\cite{feng2026gensight} extends shared video representations to video generation and dense prediction of depth, embodiment segmentation, and optical flow. These approaches demonstrate the potential of generative models for visual prediction beyond conventional image synthesis.


%% file: sec/3_method.tex
\section{Method}
\label{sec:method}

As shown in figure~\ref{fig:pipeline}, given sparse calibrated RGB observations, UniScene jointly models scene appearance, geometry, and semantics at observed and target viewpoints. Geometry is represented by per view relative depth maps and the point clouds obtained by back projecting them using camera parameters. Our framework consists of three complementary components: Unified Multi-Modal Latent Canvas, which enables joint modeling of heterogeneous scene properties within a shared generative representation; Observation Grounded Joint Generation, which grounds generation in dense visual information from observed views; and Surface Aligned Cross-View Consistency, which enforces multi-modal consistency through geometric correspondences across viewpoints.

\subsection{Unified Multi-Modal Latent Canvas}

To organize appearance, geometry, and semantics into a unified generative representation, we encode the three scene properties in a common RGB compatible format and map them into a shared latent canvas. Specifically, relative depth is normalized by the median of valid ground truth depth values in each training sample before color encoding, while semantic labels are mapped to a fixed palette~\cite{DBLP:conf/eccv/WangZKUWZCHABZS26}. A shared frozen VAE independently encodes the three modalities into appearance, geometry, and semantic latents. For each view, we concatenate these latents along the width dimension and stack different views along the temporal dimension:
\begin{equation}
Z_0=\operatorname{stack}_{v\in\mathcal V}
[A_v\Vert_w G_v\Vert_w S_v],
\label{eq:joint-canvas}
\end{equation}
where $A_v$, $G_v$, and $S_v$ denote the appearance, geometry, and semantic latents of view $v$, respectively. $\mathcal V$ includes observed and target views, $\Vert_w$ denotes width wise concatenation, and $\operatorname{stack}$ organizes views along the temporal dimension. This construction provides a unified representation that allows a single video diffusion Transformer to jointly denoise all three modalities across views.

After joint denoising, the modality wise partitions are preserved and decoded into their corresponding scene properties using the VAE decoder. RGB images are recovered directly, while numerical depth values and semantic labels are obtained through deterministic inversion of their predefined color mappings. This design treats semantic maps as explicit generation targets alongside appearance and geometry, without introducing separate task specific prediction heads.

\subsection{Observation Grounded Joint Generation}

To move beyond task specific prediction architectures, we formulate the joint prediction of appearance, geometry, and semantics as a unified generation process, using a single pretrained generative backbone without separate depth or segmentation heads or modality specific latent adapters. This design makes the generative backbone itself responsible for modeling all three scene properties, demonstrating its capacity to jointly represent and predict the visual and structural properties of 3D scenes. Specifically, we adopt the pretrained Wan2.1-I2V-14B-480P video diffusion model~\cite{wan2025software} as the generative backbone and adapt it through LoRA~\cite{hu2022iclr-lora}. To ground generation in the observed scene, a frozen DINOv3 encoder~\cite{simeoni2025dinov3} extracts dense visual features from observed RGB images. A conditioning adapter projects these features and adds spatial and view embeddings. At each Wan I2V Transformer block, unified canvas tokens serve as queries and DINOv3 tokens as keys and values, using the image branch key and value projections shared with CLIP. The separately computed DINOv3 attention output is scaled by a learnable gate and summed with the text and CLIP conditioned outputs before the shared output projection. The backbone retains Wan's image and fixed text conditioning, augmented with Plücker- ray camera conditioning. During training, the same frozen features additionally provide alignment supervision for intermediate geometry and semantic representations.

The conditioned model jointly denoises the unified latent canvas using flow matching~\cite{lipman2023flow}. Given the clean latent canvas $Z_0$, Gaussian noise $\epsilon\sim\mathcal N(0,I)$, and normalized flow time $t\in[0,1]$, the interpolation path and target velocity are defined as
\begin{equation}
Z_t=(1-t)Z_0+t\epsilon,
\qquad
v^\star=\epsilon-Z_0.
\label{eq:flow-path}
\end{equation}
Here, $Z_t$ denotes the interpolated noisy latent, and $v^\star$ is the target velocity. The flow matching objective is
\begin{equation}
\mathcal L_{\mathrm{flow}}=
\left\|
\mathcal M\odot
\left(v_\theta(Z_t,t,c)-v^\star\right)
\right\|_2^2,
\label{eq:flow-loss}
\end{equation}
where $v_\theta$ denotes the predicted velocity of the LoRA adapted denoiser, $\theta$ represents its model parameters, and $c$ collects the conditioning inputs. $\mathcal M$ is a binary supervision mask that excludes observed appearance latent positions while retaining supervision on the remaining regions, and $\odot$ denotes element wise multiplication. During training, clean observed RGB latents are supplied through Wan's separate I2V conditioning path and excluded from the appearance velocity loss, while geometry and semantic latents at all views and all modalities at target views remain supervised. At inference, the observed appearance latents are reanchored at each denoising step to their known values at the current noise level.

\begin{table*}[t]
\centering

\begin{minipage}[t]{0.49\textwidth}
\vspace{0pt}
\centering
\caption{Target-view appearance synthesis on ScanNet. PSNR and SSIM are higher is better ($\uparrow$), while LPIPS is lower is better ($\downarrow$). \red{Red}, \orange{orange}, and \yellow{yellow} indicate the best, second best, and third best results, respectively.}
\label{tab:appearance}
\footnotesize
\setlength{\tabcolsep}{2.5pt}
\renewcommand{\arraystretch}{1.15}
\begin{tabular*}{\linewidth}{@{\extracolsep{\fill}}lcccc@{}}
\toprule
Method
 & \makecell{PSNR}
 & \makecell{SSIM}
 & \makecell{LPIPS\\VGG}
 & \makecell{LPIPS\\Alex} \\
\midrule
NeRF-DFF~\cite{kobayashi2022dff} & 15.04 & 0.472 & 0.580 & 0.518 \\
Feature-3DGS~\cite{zhou2023feature3dgs} & 15.29 & 0.485 & 0.560 & 0.494 \\
pixelSplat~\cite{Charatan_2024_CVPR} & \second{20.57} & \second{0.663} & \third{0.300} & \third{0.211} \\
AnySplat~\cite{8536659ea841408fb2fef97fcc938866} & 14.82 & 0.541 & 0.465 & 0.383 \\
LSM~\cite{fan2024lsm} & 12.76 & 0.436 & 0.581 & 0.521 \\
Gaussian Grouping~\cite{Ye2024GaussianGrouping} & 16.59 & 0.539 & 0.516 & 0.429 \\
Uni3R~\cite{sun2025uni3r} & 14.52 & 0.497 & 0.574 & 0.493 \\
Gen3R~\cite{Huang_2026_CVPR} & \third{20.44} & \second{0.663} & \second{0.282} & \best{0.177} \\
\midrule
\textbf{UniScene} & \best{21.18} & \best{0.689} & \best{0.266} & \second{0.189} \\
\bottomrule
\end{tabular*}
\end{minipage}
\hfill
\begin{minipage}[t]{0.49\textwidth}
\vspace{0pt}
\centering
\caption{Semantic segmentation on ScanNet20. A dash indicates that the method does not support target-view semantic map generation. The left and right metric groups correspond to observed and target views, respectively. Both mIoU and Pixel Acc. are higher is better ($\uparrow$). \red{Red}, \orange{orange}, and \yellow{yellow} indicate the best, second best, and third best results, respectively.}
\label{tab:semantics}
\footnotesize
\setlength{\tabcolsep}{2.5pt}
\renewcommand{\arraystretch}{1.15}
\begin{tabular*}{\linewidth}{@{\extracolsep{\fill}}lcc|cc@{}}
\toprule
Method
 & \makecell{mIoU}
 & \makecell{Pixel Acc.}
 & \makecell{mIoU}
 & \makecell{Pixel Acc.} \\
\midrule
LSeg~\cite{li2022lseg} & 37.22 & 69.92 & \na & \na \\
NeRF-DFF~\cite{kobayashi2022dff} & \second{38.34} & \second{71.55} & 21.39 & 48.98 \\
Feature-3DGS~\cite{zhou2023feature3dgs} & 36.55 & \third{70.65} & \third{26.84} & \second{59.56} \\
LSM~\cite{fan2024lsm} & 26.65 & 49.24 & 25.99 & 49.15 \\
SAM~\cite{kirillov2023segment} & \third{37.49} & 57.76 & \na & \na \\
Gaussian Grouping~\cite{Ye2024GaussianGrouping} & 21.36 & 41.03 & 17.09 & 38.64 \\
Uni3R~\cite{sun2025uni3r} & 28.79 & 54.32 & \second{28.99} & \third{56.03} \\
\midrule
\textbf{UniScene} & \best{56.44} & \best{79.66} & \best{55.89} & \best{78.97} \\
\bottomrule
\end{tabular*}
\end{minipage}

\end{table*}

\subsection{Surface Aligned Cross-View Consistency.}

Joint denoising enables information exchange across modalities and viewpoints, but does not explicitly guarantee that predictions from different views agree on the same 3D surface. To address this, we introduce surface-aligned cross-view supervision, using ground-truth depth and calibrated cameras to establish 3D surface correspondences during training. For a source pixel $p$, its 3D position is transformed into the target camera and projected onto the target image:
\begin{equation}
\begin{aligned}
\mathbf X_S^\star(p)&=D_S^\star(p)K_S^{-1}\widetilde{\mathbf p},\\
\mathbf X_T^\star&=R_T^\top
(R_S\mathbf X_S^\star(p)+\mathbf t_S-\mathbf t_T),\\
q&=\pi(K_T\mathbf X_T^\star),
\end{aligned}
\label{eq:gt-correspondence}
\end{equation}
where $S$ and $T$ denote the source and target views, respectively. $D_s^\star(p)$ is the ground-truth depth at source pixel $p$, and $\widetilde{\mathbf p}$ is its homogeneous image coordinate. $K_v$ and $(R_v,\mathbf t_v)$ denote the camera intrinsics and camera-to-world pose of view $v$, respectively. $\pi$ denotes perspective projection, and $q$ is the corresponding target image location.

At geometrically corresponding surface locations, we enforce cross-view agreement in RGB appearance, semantic probabilities, and predicted relative depth. These constraints are incorporated into the corresponding modality-specific objectives, encouraging the generated modalities to remain consistent across views.

The overall training objective combines masked flow matching with modality-specific supervision:
\begin{equation}
\mathcal L=
\mathcal L_{\mathrm{flow}}
+\eta(k)\left[
\mathcal L_A+\mathcal L_G+\mathcal L_S
\right],
\label{eq:total-loss}
\end{equation}
where $\mathcal L_A$, $\mathcal L_G$, and $\mathcal L_S$ denote the aggregate objectives for RGB reconstruction, geometry regression, and semantic prediction, respectively, incorporating the corresponding reconstruction and auxiliary supervision terms with their original weights. $\eta(k)$ denotes the training step-dependent weight for these objectives, and $k$ represents the training iteration.

\begin{table*}[t]
\centering
\caption{Geometry evaluation on ScanNet. In each view group, Accuracy, Completeness, and CD evaluate point cloud geometry, while AbsRel, $\delta_{1.03}$, and $\delta_{1.25}$ evaluate per pixel geometry. Accuracy, Completeness, CD, and AbsRel are lower is better ($\downarrow$), while the $\delta$ metrics are higher is better ($\uparrow$). The first six columns report observed-view results, and the last six report target-view results. Per pixel geometry uses per view ground truth median alignment, while point cloud scale is estimated from the two observed views. \red{Red}, \orange{orange}, and \yellow{yellow} indicate the best, second best, and third best results, respectively.}
\label{tab:geometry}
\small
\setlength{\tabcolsep}{3pt}
\renewcommand{\arraystretch}{1.15}
\resizebox{\textwidth}{!}{%
\begin{tabular}{@{}l*{6}{c}|*{6}{c}@{}}
\toprule
Method
& Accuracy
& Completeness
& CD
& AbsRel
& $\delta_{1.03}$
& $\delta_{1.25}$
& Accuracy
& Completeness
& CD
& AbsRel
& $\delta_{1.03}$
& $\delta_{1.25}$ \\
\midrule
NeRF-DFF~\cite{kobayashi2022dff}
& 0.614 & 0.106 & 0.360 & 0.538 & 5.07 & 36.26
& 0.964 & 0.132 & 0.548 & 0.624 & 5.15 & 35.44 \\

Feature-3DGS~\cite{zhou2023feature3dgs}
& 0.389 & 0.209 & 0.299 & 0.368 & 7.88 & 49.83
& 0.386 & 0.211 & 0.298 & 0.337 & 8.12 & 51.90 \\

pixelSplat~\cite{Charatan_2024_CVPR}
& 0.618 & 0.088 & 0.353 & 0.408 & 12.95 & 68.59
& 1.370 & \second{0.085} & 0.728 & 0.758 & 11.42 & 64.19 \\

AnySplat~\cite{8536659ea841408fb2fef97fcc938866}
& \third{0.095} & 0.096 & 0.096 & 0.111 & 26.00 & 88.43
& \second{0.097} & \third{0.101} & \second{0.099} & \third{0.123} & 25.51 & \third{86.63} \\

LSM~\cite{fan2024lsm}
& 0.151 & 0.148 & 0.150 & 0.236 & 19.04 & 73.40
& 0.145 & 0.172 & 0.158 & 0.228 & 18.17 & 72.71 \\

Gaussian Grouping~\cite{Ye2024GaussianGrouping}
& 0.295 & 0.216 & 0.255 & 0.307 & 7.59 & 50.67
& 0.302 & 0.208 & 0.255 & 0.303 & 8.32 & 53.02 \\

Uni3R~\cite{sun2025uni3r}
& 0.126 & 0.146 & 0.136 & 0.143 & 18.29 & 80.80
& 0.125 & 0.152 & 0.138 & 0.136 & \third{20.56} & 82.37 \\

Gen3R~\cite{Huang_2026_CVPR}
& 0.122 & 0.155 & 0.138 & 0.118 & 19.82 & 86.63
& \third{0.116} & 0.158 & \third{0.137} & \second{0.119} & \second{21.77} & \second{87.21} \\

GenCeption~\cite{DBLP:conf/eccv/WangZKUWZCHABZS26}
& 0.115 & \second{0.068} & \third{0.092} & \third{0.077} & \third{44.83} & \third{95.90}
& \na & \na & \na & \na & \na & \na \\

Depth Anything V2~\cite{yang2024neurips-depth}
& \second{0.079} & \third{0.071} & \second{0.075} & \second{0.056} & \second{47.76} & \best{96.82}
& \na & \na & \na & \na & \na & \na \\

\midrule
\textbf{UniScene}
& \best{0.059} & \best{0.053} & \best{0.056} & \best{0.055} & \best{50.30} & \second{96.62}
& \best{0.061} & \best{0.057} & \best{0.059} & \best{0.061} & \best{48.47} & \best{95.58} \\
\bottomrule
\end{tabular}%
}
\end{table*}

%% file: sec/4_exp.tex
\section{Experiments}

\subsection{Experimental Setup}
\label{sec:experimental-setup}

\paragraph{The ScanNet Dataset.}
We conduct all training and evaluation of UniScene on ScanNet~\cite{dai2017scannet}, a standard indoor 3D benchmark that provides synchronized RGB-D sequences, accurately calibrated camera parameters, and dense per-pixel semantic annotations. We follow the standard scene-level split, with 566 training, 70 validation, and 71 test scenes. Repeated scans of the same physical scene are assigned to the same partition to prevent data leakage. All semantic labels are mapped to the standard 20 ScanNet benchmark categories for consistent evaluation. Each training sample comprises three views, where one or two are randomly selected as observations and the rest serve as supervision targets. During evaluation, two observed RGB images and their calibrated camera parameters are input to predict target-view appearance and geometry, as well as semantics for both observed and target viewpoints.

\paragraph{Implementation Details.}
We adopt Wan2.1-I2V-14B-480P~\cite{wan2025software} as the generative backbone, whose frozen pretrained VAE encodes RGB, color-encoded depth, and palette-encoded semantics into latent representations. LoRA~\cite{hu2022iclr-lora} is applied to adapt all attention projection layers, with a rank of 32 and scaling parameter $\alpha=64$. Frozen DINOv3~\cite{simeoni2025dinov3} provides discriminative visual conditioning and auxiliary supervision for geometry and semantic prediction, alongside the native CLIP~\cite{Radford_2021_ICML}, UMT5~\cite{chung2023unimax}, and camera conditioning modules. We train all models at \(256\times256\) resolution for 16,500 gradient updates on four A100 GPUs, with an effective batch size of eight. During inference, we use 20 sampling steps to generate all multi-modal outputs.

\begin{figure}[!t]
    \centering
    \includegraphics[width=\linewidth]{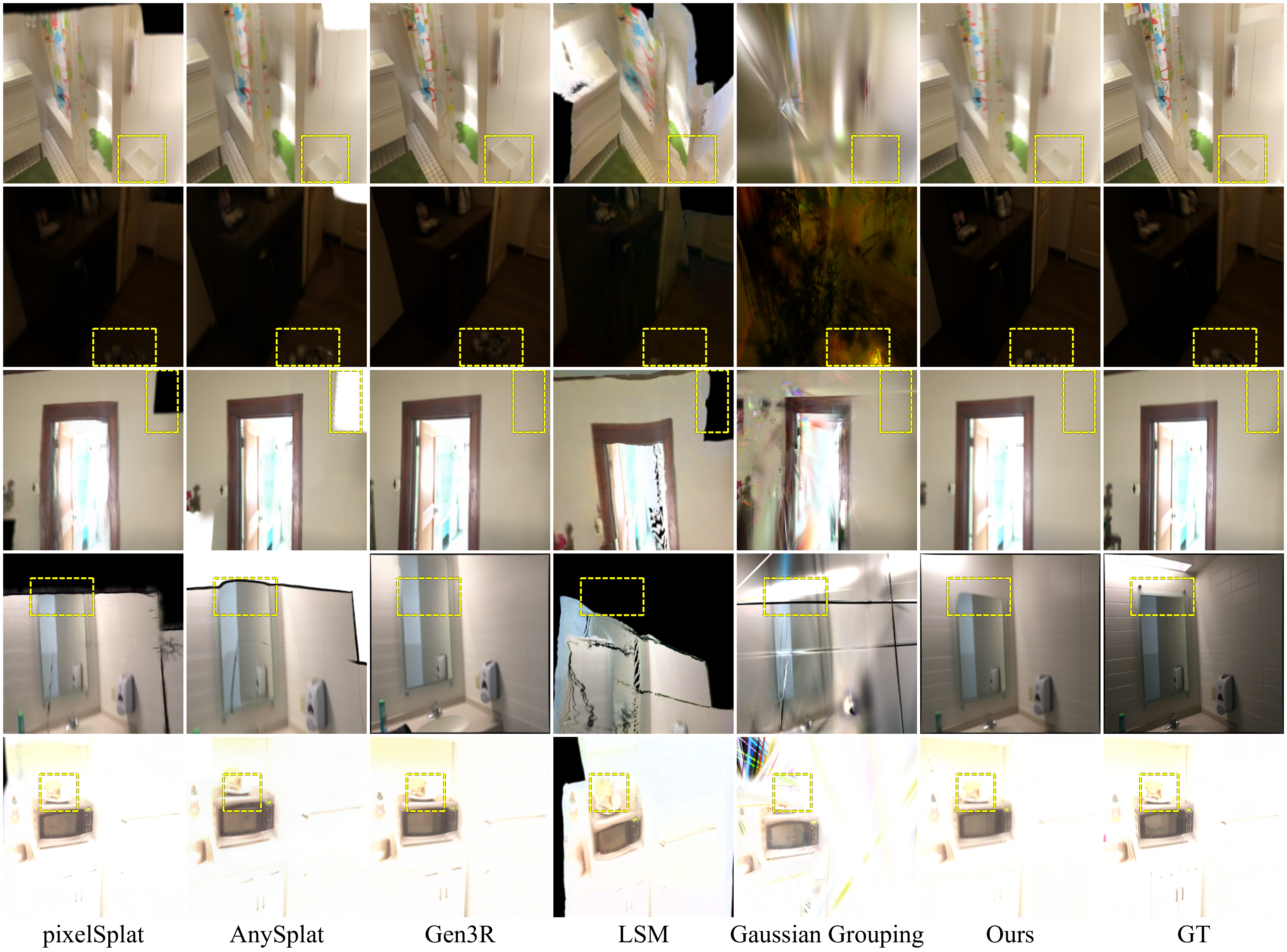}
    \caption{Qualitative comparison of target-view appearance synthesis on ScanNet.}
    \label{fig:appearance}
\end{figure}
\begin{figure}[!t]
    \centering
    \includegraphics[width=\linewidth]{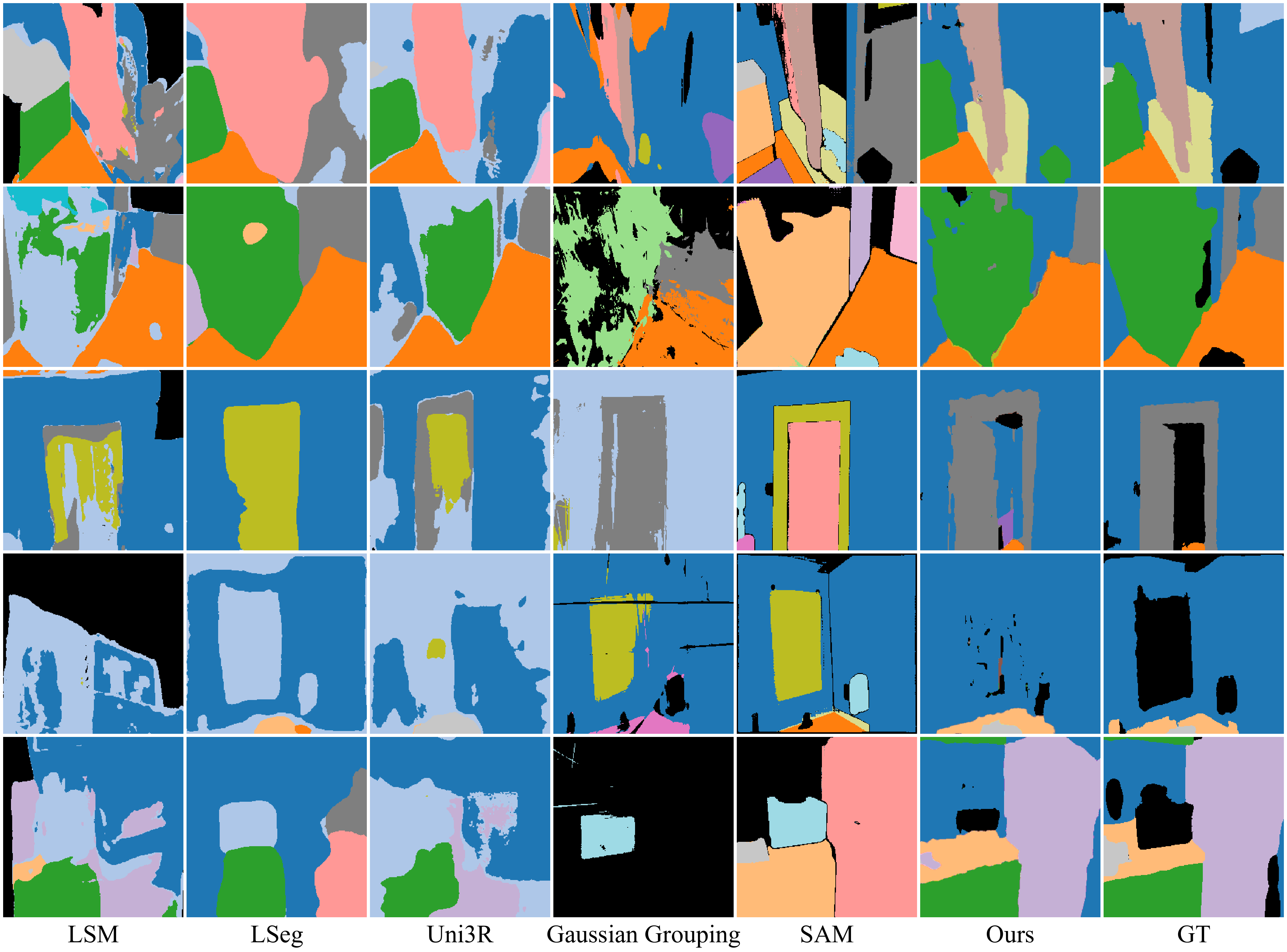}
    \caption{Qualitative comparison of semantic predictions at observed and target viewpoints on ScanNet20.}
    \label{fig:semantics}
\end{figure}

\paragraph{Evaluation Protocol.}
NeRF-DFF~\cite{kobayashi2022dff}, Feature-3DGS~\cite{zhou2023feature3dgs}, and Gaussian Grouping~\cite{Ye2024GaussianGrouping} are fitted independently via per-scene optimization to each test triplet, using only the two provided observed views as input. Other reproducible baseline methods are evaluated locally with their publicly released pretrained weights, without additional per-test fine-tuning. All semantic predictions are evaluated in the standard ScanNet20 label space following the official benchmark protocol.

For depth evaluation, each view receives an independent median ratio scale factor estimated from pixels with both valid ground truth and valid predicted depths. All depth metrics are computed over the full set of valid ground truth pixels, with invalid predictions retained in the total pixel denominator and uniformly counted as failures for both \(\delta\) thresholds.

For point cloud evaluation, valid paired pixels from both observed views are pooled to estimate a single global scale, which is consistently applied to both observed and target-view predictions. Target-view ground truth depth is used only to define the valid evaluation support and construct reference point clouds, and is never accessed as input during inference. Since baselines differ in training supervision forms and inference pipeline settings,  comparisons reflect their respective published configurations rather than performance under strictly identical training conditions.

\subsection{Main Results}
\label{sec:main-results}

\begin{table*}[!t]
\centering
\caption{Comparison of geometry sources and semantic readout configurations on ScanNet. All variants use 16,500 training updates and the same 71 fixed ScanNet test triplets. Appearance metrics are evaluated on target views, while semantic and geometry metrics are evaluated on observed views. LSeg variants use the same frozen LSeg and semantic codec for semantic readout. Best results are highlighted in bold, including ties.}
\label{tab:component-ablation}
\small
\setlength{\tabcolsep}{2.5pt}
\renewcommand{\arraystretch}{1.15}
\resizebox{\textwidth}{!}{%
\begin{tabular}{@{}lcc*{4}{c}*{2}{c}*{6}{c}@{}}
\toprule
Variant & \multicolumn{1}{c}{Geometry} & \multicolumn{1}{c}{Semantic} & \multicolumn{4}{c}{Appearance} & \multicolumn{2}{c}{Semantics} & \multicolumn{6}{c}{Geometry} \\
\cmidrule(lr){2-2}\cmidrule(lr){3-3}\cmidrule(lr){4-7}\cmidrule(lr){8-9}\cmidrule(lr){10-15}
 & Source & Readout & PSNR $\uparrow$ & SSIM $\uparrow$ & LPIPS-V $\downarrow$ & LPIPS-A $\downarrow$ & mIoU $\uparrow$ & Pixel Acc. $\uparrow$ & Acc. $\downarrow$ & Comp. $\downarrow$ & CD $\downarrow$ & AbsRel $\downarrow$ & $\delta_{1.03}$ $\uparrow$ & $\delta_{1.25}$ $\uparrow$ \\
\midrule
\textbf{UniScene} & Wan & Palette & \textbf{21.18} & 0.689 & \textbf{0.266} & \textbf{0.189} & \textbf{56.44} & \textbf{79.66} & \textbf{0.059} & \textbf{0.053} & \textbf{0.056} & \textbf{0.055} & \textbf{50.30} & \textbf{96.62} \\
A1 & Wan & LSeg & 20.57 & 0.689 & 0.302 & 0.244 & 48.73 & 66.56 & 0.130 & 0.095 & 0.113 & 0.127 & 22.90 & 88.04 \\
A2 & VGGT & Palette & 20.49 & \textbf{0.690} & 0.323 & 0.264 & 27.54 & 60.19 & 0.186 & 0.370 & 0.278 & 0.224 & 11.91 & 64.62 \\
A3 & VGGT & LSeg & 20.44 & 0.683 & 0.311 & 0.252 & 46.94 & 66.13 & 0.186 & 0.370 & 0.278 & 0.224 & 11.91 & 64.62 \\
\bottomrule
\end{tabular}%
}
\end{table*}

\begin{table}[!t]
\centering
\caption{Comparison of target-view semantic and geometry results on 71 fixed ScanNet test triplets. Best results are highlighted in bold, including ties.}
\label{tab:reprojection-ablation}
\footnotesize
\setlength{\tabcolsep}{3pt}
\renewcommand{\arraystretch}{1.15}
\resizebox{\columnwidth}{!}{%
\begin{tabular}{@{}lcc|ccc@{}}
\toprule
Configuration
& mIoU $\uparrow$
& Pixel Acc. $\uparrow$
& AbsRel $\downarrow$
& $\delta_{1.03}$ $\uparrow$
& $\delta_{1.25}$ $\uparrow$ \\
\midrule
Wan-G + Wan-S
& \textbf{55.89} & \textbf{78.97}
& \textbf{0.061}
& \textbf{48.47} & \textbf{95.58} \\
Wan-G + LSeg-S
& 45.04 & 64.19
& \textbf{0.061}
& \textbf{48.47} & \textbf{95.58} \\
VGGT-G + Wan-S
& \textbf{55.89} & \textbf{78.97}
& 0.208
& 34.53 & 81.01 \\
VGGT-G + LSeg-S
& 44.58 & 64.50
& 0.208
& 34.53 & 81.01 \\
\bottomrule
\end{tabular}%
}
\end{table}

\paragraph{Quantitative Analysis}
Table~\ref{tab:appearance} reports target-view appearance synthesis results under standard image quality metrics. UniScene achieves the best PSNR (21.18,dB), SSIM (0.689), and LPIPS-VGG (0.266) among the compared methods, while ranking second in LPIPS-Alex with a narrow gap to the top result. Compared with Gen3R, it improves PSNR by 0.74,dB and reduces LPIPS-VGG from 0.282 to 0.266, demonstrating competitive novel-view appearance synthesis performance.

Table~\ref{tab:semantics} presents semantic prediction results evaluated at both observed and target viewpoints. UniScene achieves 56.44\% and 55.89\% mIoU on the two settings respectively, with a difference of only 0.55 percentage points between input and unseen views. The consistently comparable results indicate that the unified generative representation effectively supports reliable semantic prediction at both observed and unseen viewpoints.

Table~\ref{tab:geometry} presents a comprehensive evaluation of geometric prediction in terms of depth estimation and point cloud reconstruction at both observed and target viewpoints. UniScene achieves Chamfer distances of 0.0563 m and 0.059 m at observed and target viewpoints, respectively, indicating its ability to recover accurate 3D structures even from unseen perspectives. Under per-view median alignment, the corresponding depth AbsRel values are 0.055 and 0.061, demonstrating consistent geometric prediction across viewpoints. Notably, at target viewpoints, UniScene reduces AbsRel from 0.119 achieved by Gen3R to 0.061, corresponding to a relative improvement of 48.7\%. These results suggest that jointly modeling appearance, geometry, and semantics within a unified generative framework facilitates geometric understanding while preserving reliable scene structures beyond the observed views.

\begin{figure}[!t]
    \centering
    \includegraphics[width=\linewidth]{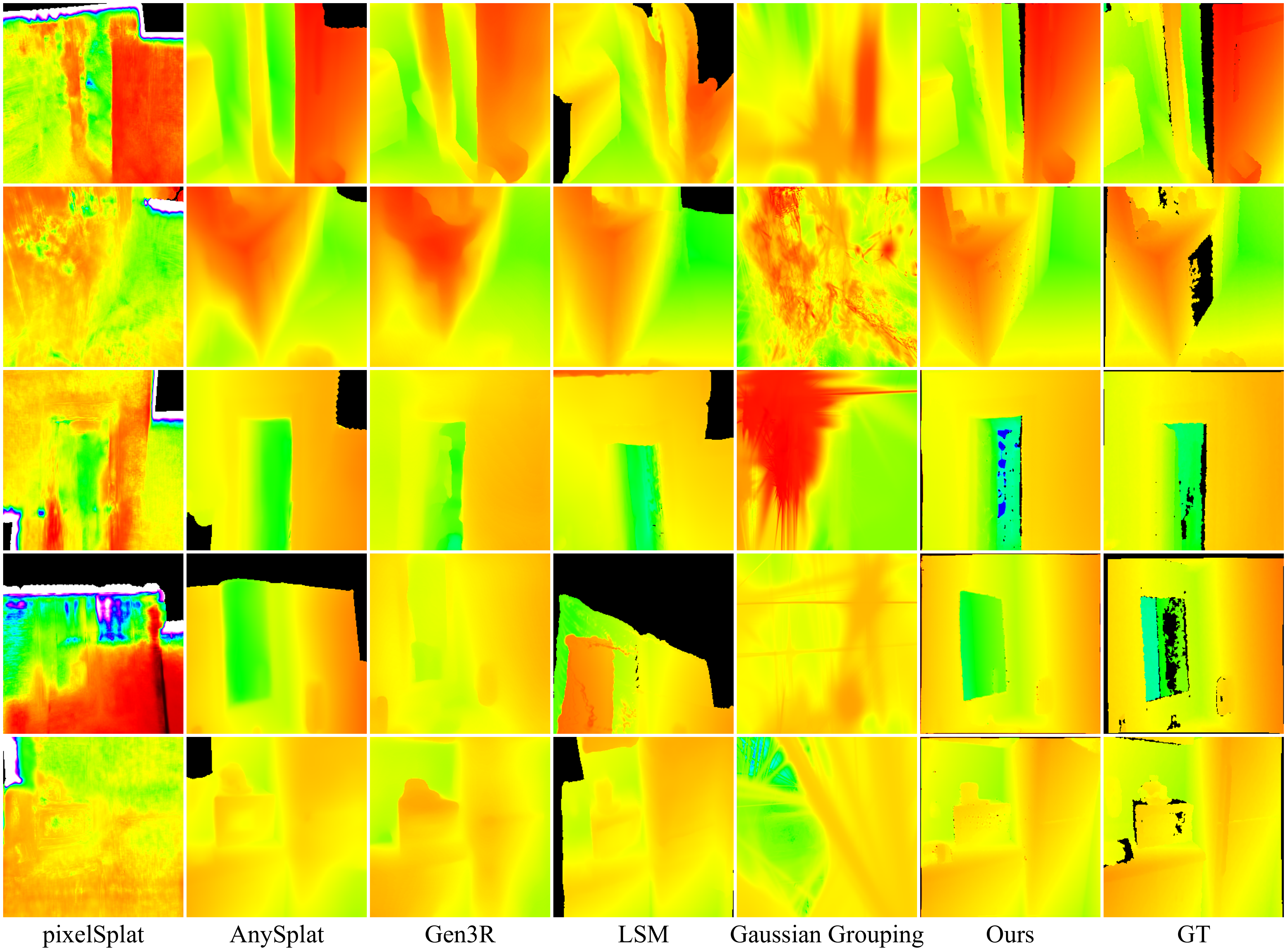}
    \caption{Qualitative comparison of geometric predictions at observed and target viewpoints on ScanNet.}
    \label{fig:geometry}
\end{figure}

\paragraph{Qualitative Analysis}
Figures~\ref{fig:appearance}--\ref{fig:geometry} provide intuitive qualitative comparisons across all three prediction modalities. Figure~\ref{fig:appearance} compares the visual fidelity of target-view appearance synthesis, while Figure~\ref{fig:semantics} shows semantic predictions at both observed and target viewpoints. Figure~\ref{fig:geometry} visualizes the corresponding predicted depth maps and reconstructed point cloud geometry. Taken together, these results clearly illustrate how UniScene jointly generates appearance, geometry, and semantic content within a shared generative process from sparse observations.

\begin{table*}[!t]
\centering
\caption{Comparison of separate modality-specific models and joint multi-modal generation on 71 fixed ScanNet test triplets. The three metric groups report appearance, geometry, and semantic prediction results, respectively. Separate models predict only their corresponding modalities, while joint configurations predict all three modalities. All metrics are evaluated at target viewpoints. Accuracy, Completeness, and CD are reported in meters; AbsRel is dimensionless; $\delta_{1.03}$, $\delta_{1.25}$, mIoU, and Pixel Acc. are reported in percentages. Best results are highlighted in bold, including ties.}
\label{tab:separate-vs-unified}
\small
\setlength{\tabcolsep}{4pt}
\renewcommand{\arraystretch}{1.15}
\resizebox{\textwidth}{!}{%
\begin{tabular}{@{}l*{4}{c}|*{6}{c}|*{2}{c}@{}}
\toprule
Configuration
& \multicolumn{4}{c|}{Appearance}
& \multicolumn{6}{c|}{Geometry}
& \multicolumn{2}{c}{Semantics} \\
\cmidrule(l){2-5}
\cmidrule(l){6-11}
\cmidrule(l){12-13}
& PSNR $\uparrow$
& SSIM $\uparrow$
& LPIPS-V $\downarrow$
& LPIPS-A $\downarrow$
& Accuracy $\downarrow$
& Completeness $\downarrow$
& CD $\downarrow$
& AbsRel $\downarrow$
& $\delta_{1.03}$ $\uparrow$
& $\delta_{1.25}$ $\uparrow$
& mIoU $\uparrow$
& Pixel Acc. $\uparrow$ \\
\midrule
Separate RGB
& 15.75 & 0.543 & 0.464 & 0.406
& -- & -- & -- & -- & -- & --
& -- & -- \\

Separate Geometry
& -- & -- & -- & --
& 0.262 & 0.202 & 0.232 & 0.270 & 9.69 & 57.03
& -- & -- \\

Separate Semantics
& -- & -- & -- & --
& -- & -- & -- & -- & -- & --
& 6.63 & 27.15 \\

Joint w/o Cross-Modal Attention
& 20.00 & 0.659 & 0.308 & 0.218
& 0.258 & 0.205 & 0.231 & 0.277 & 9.48 & 55.79
& 12.15 & 37.09 \\

Full UniScene
& \textbf{21.18} & \textbf{0.689} & \textbf{0.266} & \textbf{0.189}
& \textbf{0.061} & \textbf{0.057} & \textbf{0.059} & \textbf{0.061}
& \textbf{48.47} & \textbf{95.58}
& \textbf{55.89} & \textbf{78.97} \\
\bottomrule
\end{tabular}%
}
\end{table*}

\subsection{Ablation Study}
\label{sec:ablation}

We conduct ablation studies to examine UniScene's key design choices, focusing on its unified generative formulation. We assess whether geometry and semantics can be recovered from a shared generative representation, whether direct generation is more effective than geometric reprojection, and how joint modeling and cross-modal interaction contribute to multi-modal prediction.

\paragraph{Geometry Source and Semantic Readout.}
To assess whether geometry and semantics can be recovered within the shared generative framework, we compare geometry sources and semantic readouts. Table~4 reports target-view appearance and observed-view semantic and geometry metrics. The full UniScene configuration achieves the highest observed-view mIoU of 56.44\%. With Wan-generated geometry, replacing palette decoding with LSeg reduces mIoU from 56.44\% to 48.73\%. Under VGGT-based geometry, LSeg raises mIoU from 27.54\% to 46.94\%, but remains 9.50 points below Wan geometry with palette decoding. For geometry, direct generation substantially reduces the point cloud Chamfer distance from 0.278 to 0.056 and AbsRel from 0.224 to 0.055, indicating gains in both reconstructed surfaces and per-pixel estimates. These results favor directly modeling geometry and semantics within the shared generative representation.

\paragraph{Direct Generation vs. Geometric Reprojection.}
To investigate whether target-view properties are better generated directly or transferred from observed views through geometric reprojection, we compare four configurations on the same 71 fixed test triplets. As shown in Table~5, palette-based semantic generation outperforms LSeg readout under both geometry sources, achieving 55.89\% mIoU versus 45.04\% with Wan geometry, and 55.89\% versus 44.58\% with VGGT geometry. Pixel Acc. follows the same trend (78.97\% versus 64.19\% and 64.50\%). In contrast, replacing Wan-generated geometry with VGGT-based reprojection increases AbsRel from 0.061 to 0.208 and reduces $\delta_{1.03}$ and $\delta_{1.25}$ from 48.47\% and 95.58\% to 34.53\% and 81.01\%. For a fixed geometry source, changing semantic readout leaves geometry metrics unchanged but changes semantic scores. This indicates that semantic decoding primarily affects category recovery, while the geometry source determines geometric accuracy. Direct generation therefore provides more accurate target-view geometry while retaining stronger semantic predictions.

\paragraph{Separate vs. Joint Multi-Modal Generation.}
To examine whether a single generative backbone can replace modality-specific predictors, we compare separate RGB, geometry, and semantic models with joint generation on 71 fixed test triplets. All configurations use the same training budget. As shown in Table~\ref{tab:separate-vs-unified}, joint generation without cross-modal attention improves appearance over Separate RGB (PSNR: 15.75 to 20.00; LPIPS-V: 0.464 to 0.308) and semantics over Separate Semantics (mIoU: 6.63\% to 12.15\%; Pixel Acc.: 27.15\% to 37.09\%), while maintaining geometry performance comparable to Separate Geometry (AbsRel: 0.277 vs. 0.270; CD: 0.231 vs. 0.232). This suggests that a shared latent canvas enables useful cross-task information sharing, although joint denoising alone remains insufficient for accurate geometry and semantic prediction.

\paragraph{Effect of Cross-Modal Attention.}
To evaluate the contribution of cross-modal information exchange, we compare Full UniScene with a joint-generation variant that removes cross-modal attention. Attention operates over the appearance, geometry, and semantic latents. The variants share initialization, data, training iterations, and backbone, differing only in cross-modal attention. As shown in Table~\ref{tab:separate-vs-unified}, enabling cross-modal attention improves all three modalities: PSNR increases from 20.00 to 21.18, mIoU from 12.15\% to 55.89\%, and Pixel Acc. from 37.09\% to 78.97\%. Geometry also improves substantially, with AbsRel decreasing from 0.277 to 0.061 and CD from 0.231 to 0.059. These gains indicate that cross-modal interaction lets the shared canvas exchange complementary modality-specific cues, strengthening joint scene prediction.

%% file: sec/5_conclusion.tex
\section{Conclusion}
\label{sec:conclusion}

We presented UniScene, a framework that jointly predicts RGB images, relative depth maps, and semantic maps from sparse RGB observations with known camera parameters.
A pretrained video diffusion model denoises all three modalities on a shared latent canvas, conditioned on DINOv3 features from the observed views.
Training uses correspondences derived from ground truth depth to supervise predictions across views, and semantic labels are decoded from the generated colors without a separate prediction head at inference.
On ScanNet target views, UniScene achieves a PSNR of 21.18\,dB, an mIoU of 55.89\%, and a depth AbsRel of 0.061 after scale alignment to ground truth.

%% file: sec/6_acknowledgments.tex
\section*{Acknowledgments}
This work was partially supported by the National Natural Science Foundation of China (NSFC) under Grant Nos. 62606500, 42476194, and U24A20242, the Natural Science Foundation of Shandong Province under Grant Nos. ZR2024MF097 and 2026HWYQ-026, and the Natural Science Foundation of Hainan Province under Grant No. 425MS106.